%% file: main-v1-clean.tex
\documentclass[letterpaper,10pt,journal,twoside]{IEEEtran}
\IEEEoverridecommandlockouts

\usepackage[utf8]{inputenc}
\usepackage[T1]{fontenc}
\usepackage[english]{babel}
\usepackage{microtype}
\usepackage{textcomp}
\usepackage{nicefrac}
\usepackage{gensymb}

\usepackage[table,dvipsnames]{xcolor}

\usepackage{amsmath,amssymb,amsfonts}
\usepackage{mathtools}
\usepackage{bm}
\usepackage{extarrows}
\usepackage{cases}

\usepackage{graphicx}
\usepackage{epstopdf}
\usepackage{svg}
\usepackage{adjustbox}

\usepackage{array}
\usepackage{booktabs}
\usepackage{multirow}
\usepackage{makecell}
\usepackage{diagbox}

\usepackage[
    caption=false,
    font=normalsize,
    labelfont=sf,
    textfont=sf
]{subfig}

\usepackage{float}
\usepackage{stfloats}
\usepackage{wrapfig}

\usepackage{algorithm}
\usepackage{algorithmic}

\usepackage{tikz}
\usetikzlibrary{
    shapes.geometric,
    arrows.meta,
    positioning,
    calc,
    fit,
    backgrounds,
    shadings
}

\usepackage{pgfplots}
\usepgfplotslibrary{statistics}
\pgfplotsset{compat=1.18}

\usepackage[normalem]{ulem}
\usepackage{soul}
\usepackage{comment}
\usepackage{verbatim}
\usepackage{xargs}
\usepackage{todonotes}
\usepackage{bbding}
\usepackage{fancyhdr}
\usepackage[switch]{lineno}

\usepackage{duckuments}
\usepackage{blindtext}
\usepackage{lipsum}

\usepackage[noadjust]{cite}
\usepackage{url}
\usepackage{hyperref}
\usepackage{cleveref}

\hypersetup{
    colorlinks=true,
    linkcolor=black,
    citecolor=black,
    urlcolor=blue
}

\definecolor{colorInput}{RGB}{100,100,100}
\definecolor{colorScene}{RGB}{41,128,185}
\definecolor{colorCost}{RGB}{192,57,43}
\definecolor{colorSelect}{RGB}{39,174,96}
\definecolor{colorRoute}{RGB}{243,156,18}

\newif\ifshowchanges
\showchangestrue

\newif\ifshowauthorcomments
\showauthorcommentstrue

\ifshowchanges

    \DeclareRobustCommand{\remtext}[1]{%
        \textcolor{red}{\sout{#1}}%
    }

    \newenvironment{addblock}
        {\par\begingroup\color{blue}}
        {\par\endgroup}

\else

    \DeclareRobustCommand{\remtext}[1]{}

    \excludecomment{remblock}

\fi

\newsavebox{\RTSPdeletedbox}

\ifshowauthorcomments

    \DeclareRobustCommand{\ishaan}[1]{%
        {\color{magenta}IM:#1}%
    }

    \DeclareRobustCommand{\ssg}[1]{%
        {\color{cyan}SS:#1}%
    }

\else

    \DeclareRobustCommand{\ishaan}[1]{}
    \DeclareRobustCommand{\ssg}[1]{}

\fi

\begin{document}
\raggedbottom
\setlength{\textfloatsep}{5pt}
\title{RTSP-Net: RL-Based Robotic Task Sequencing for Manipulators in Obstacle-rich Environments\vspace{-0.1cm} }

\author{Ishaan Mehta\textsuperscript{1}, 
        Sharareh Taghipour\textsuperscript{1},  
        and Sajad Saeedi\textsuperscript{2}
\thanks{
\textsuperscript{1}Toronto Metropolitan University \textsuperscript{2}University College London \newline   \hspace* {1.em}\{ishaan.mehta, sharareh\}@torontomu.ca; s.saeedi@ucl.ac.uk
\newline \hspace*{0.8em} }}
\maketitle
\begin{abstract}
    The Robotic Task Sequencing Problem (RTSP) for manipulators involves determining the order in which targets are visited and selecting a joint configuration for each target pose from multiple inverse-kinematics solutions. Existing approaches often use straight-line distance approximations to estimate motion costs, which can underestimate obstacle-induced detours in cluttered environments. While precomputing pairwise motion costs is practical for fixed targets in static settings, it becomes computationally expensive in applications such as inspection, cleaning, and disinfection, where target sets and environments may change. To address this, we propose RTSP-Net, a hierarchical reinforcement learning framework that takes a scene point cloud, target poses, and their candidate manipulator configurations as input and outputs a visiting sequence with one configuration per target. RTSP-Net is trained across six environment types with varying obstacle layouts, using a scene-conditioned neural cost model to estimate transition costs and provide training rewards. Experiments show sequence-length reductions of up to $27\%$ in in-distribution environments and $19\%$ in out-of-distribution scenarios without retraining. RTSP-Net maintains sub-second inference for all tested problem sizes up to $500$ targets, achieving up to $43\times$ speedup (using GPU acceleration) in configuration selection and sequence generation over the baseline. Additional videos and code are available at \url{https://sites.google.com/view/rtsp-net/}.
\end{abstract}
\IEEEpeerreviewmaketitle

\section{Introduction}

Robotic manipulators perform repeated target visits in manufacturing~\cite{suarez2018robotsp} and service applications such as UV surface disinfection~\cite{giusti2021balto} and inspection~\cite{tugal2023contact}. These operations motivate the Robotic Task Sequencing Problem (RTSP)~\cite{alatartsev2015robotic}, which determines an efficient order for visiting a set of targets (see Fig.~\ref{fig:architecture}). Relevant service tasks include irradiating multiple surface locations, inspecting predefined sensor poses, and scanning objects. We focus on the subset of service tasks where target visits have no precedence constraints and completing one visit does not affect the feasibility of the others. Efficient sequencing is therefore useful for reducing travel and planning delays when target sets or obstacle layouts vary between deployments.

\par
RTSP extends the Traveling Salesman Problem (TSP)~\cite{anbuudayasankar2014survey} by requiring both target sequencing and inverse kinematics (IK) configuration selection. Since a manipulator can often reach a target through multiple IK solutions, the chosen configuration affects the cost of subsequent motions and the feasibility of collision-free trajectories. As a result, RTSP introduces a significantly larger search space than classical TSP. The problem becomes even more challenging in cluttered environments, where motion costs depend strongly on obstacle geometry and the structure of the robot's configuration space. Accurately estimating these costs is computationally expensive, yet essential for generating efficient task sequences.

Existing RTSP approaches reduce computation through geometric cost approximations~\cite{wong2020novel} or motion structures precomputed for particular environments~\cite{sukkar2025multi}. Learning-based methods have also explored sequencing with simplified trajectory models~\cite{dong2023optimizing}. These approaches motivate a framework that couples sequencing and IK selection with scene-dependent motion-cost prediction while supporting fast application to new obstacle layouts.

To address these challenges, we propose RTSP-Net (Fig.~\ref{fig:architecture}), a hierarchical reinforcement learning framework for target sequencing and IK configuration selection in cluttered workspaces. RTSP-Net predicts the visiting order and selects one configuration for each target. The main contributions are threefold:
1) We introduce a hierarchical architecture comprising a Set-Transformer Configuration Selection Module and an autoregressive Routing Network. The modules are trained sequentially, with configuration selection evaluated through the predicted costs of complete sequences produced by the learned routing network.
2) We develop a scene-conditioned neural cost model that approximates transition path lengths from point clouds and configuration pairs. Its predictions supply training rewards and a routing bias without requiring scene-specific motion-graph construction.
3) We evaluate a single trained policy without retraining on held-out in-distribution instances and out-of-distribution scenes formed by rearranging and reorienting familiar obstacle primitives into new structures and layouts. RTSP-Net reduces sequence length by up to $27\%$ and $19\%$, respectively. It maintains sub-second inference and achieves up to $43\times$ speedup (using GPU acceleration) in configuration selection and sequence generation over the baseline.

\section{Literature Review}
\label{sec:litr}

Early RTSP methods formulated the problem as a Generalized Traveling Salesman Problem (GTSP), treating the IK solutions of each target as a cluster and searching for the optimal tour~\cite{kolakowska2014constraint,hess2012null}.
These formulations jointly consider sequencing and configuration selection, but their search space grows rapidly with the number of targets and IK candidates.

To improve efficiency, RoboTSP~\cite{suarez2018robotsp} decoupled target sequencing from configuration selection, while later work introduced IK pruning~\cite{li2022efficient}. Cluster-TSP (CTSP)~\cite{wong2020novel} instead clusters IK solutions before performing inter- and intra-cluster sequencing. These methods improve scalability, but their task- or configuration-space distance surrogates can underestimate obstacle-avoiding path lengths.
RTSP-Net learns configuration selection and routing using transition costs predicted by a scene-conditioned neural cost model.

Several approaches explicitly model environmental structure by approximating obstacles with bump-surface representations and combining them with evolutionary optimization~\cite{zacharia2013task}. More recently, Sukkar et al.~\cite{sukkar2025multi} proposed the
Hausdorff Approximation Planner (HAP), which precomputes task-space subspaces and task-to-configuration mappings using $\epsilon$-Gromov--Hausdorff approximations. HAP supports repeated sequencing around known static structures and adapts trajectories to additional obstacles online. These mappings depend on the assumed static scene structure and may require updating when it changes. RTSP-Net instead uses a neural cost model to estimate transition costs from the scene point cloud and pairs of robot configurations, without constructing a scene-specific motion graph.

Learning-based RTSP methods remain limited. Dong et al.~\cite{dong2023optimizing} combined reinforcement learning with polynomial trajectory interpolation for spot-welding tasks,
while Li et al.~\cite{li2024synchronized} combined learned cooperative costs and feasibility predictions with dual-arm task scheduling, without explicitly selecting among per-target IK candidates.

RTSP-Net explicitly selects among IK candidates and uses a scene-conditioned cost model for training rewards, routing-cost estimates, and scene features. This design couples configuration selection with routing under a learned motion-cost objective. We evaluate its sequence quality and transfer to unseen layouts and compositions of familiar geometric primitives.

\section{Background} \label{sec:BG}
In this section, we provide a mathematical formulation of the RTSP and review the background on neural TSP methods.
\vspace{-0.5cm}
\subsection{Neural TSP}
TSP~\cite{alanzi2025solving} seeks the shortest tour that visits each of $N$ cities exactly once and returns to the starting city. Given a set of city coordinates $\mathcal{G} =\{x_i\}_{i=1}^{N}$, where $x_i \in \mathbb{R}^2$, the objective is to find a permutation $\tau$ (of set $\mathcal{G}$) that minimizes the total tour length. Recent learning-based methods achieve near-optimal TSP solutions with lower computation times~\cite{liu2023good}. Autoregressive transformers encode nodes and construct tours sequentially, commonly using reinforcement learning. We adopt this routing framework using the memory-efficient Pointerformer architecture~\cite{jin2023pointerformer}. However, existing neural TSP methods focus on Euclidean routing without inverse kinematics constraints or scene-dependent motion costs, limiting their applicability to RTSP.

\begin{figure*}[t]
\centering
\definecolor{rtCost}{RGB}{174,68,77}%
\definecolor{rtSelect}{RGB}{43,125,96}%
\definecolor{rtRoute}{RGB}{191,119,38}%
\definecolor{rtScene}{RGB}{47,85,155}%
\definecolor{rtQuery}{RGB}{128,77,158}%
\begin{tikzpicture}[x=1cm,y=1cm,
 >={Stealth[length=3pt,width=2.8pt]},
 block/.style={draw=black!48,fill=white,rounded corners=2pt,line width=.45pt,
   font=\sffamily\fontsize{7}{7.8}\selectfont,align=center,inner sep=2.5pt,
   minimum height=.48cm,text width=1.48cm},
 data/.style={block,draw=rtScene!70!black,fill=rtScene!7,minimum height=.42cm},
 emb/.style={block,draw=rtScene,line width=.85pt},
 arr/.style={->,black!75,line width=.55pt},
 scene/.style={->,rtScene,dashed,line width=.8pt,
   preaction={draw=white,line width=2pt}},
 reward/.style={->,rtCost!90!black,dash pattern=on 2pt off 1.5pt,line width=.8pt},
 query/.style={->,rtQuery,dash pattern=on 4pt off 2pt,line width=.8pt},
 title/.style={font=\sffamily\bfseries\fontsize{6}{9}\selectfont,inner sep=0pt},
 lab/.style={font=\fontsize{7}{7.7}\selectfont,inner sep=1.4pt,fill=white},
 panel/.style={rounded corners=4pt,line width=.7pt},
 flow/.style={->,black!65,line width=.8pt}]
\shade[panel,draw=rtCost!60!black,top color=rtCost!4,bottom color=rtCost!13] (3.1,-0.1) rectangle (6.72,3.46);
\node[title,text=rtCost!65!black] at (4.91,0.15) {Neural Cost Model $f_c$};
\shade[panel,draw=rtSelect!60!black,top color=rtSelect!4,bottom color=rtSelect!13] (6.98,-0.1) rectangle (11.38,3.46);
\node[title,text=rtSelect!65!black] at (9.18,0.15) {Configuration Selection $\pi_\theta$};
\shade[panel,draw=rtRoute!60!black,top color=rtRoute!4,bottom color=rtRoute!13] (11.64,-0.1) rectangle (14.48,3.46);
\node[title,text=rtRoute!65!black] at (13.06,0.15) {Routing Network $\pi_\phi$};
\node[anchor=south west,inner sep=0] at (0,1.18) {\includegraphics[width=2.76cm]{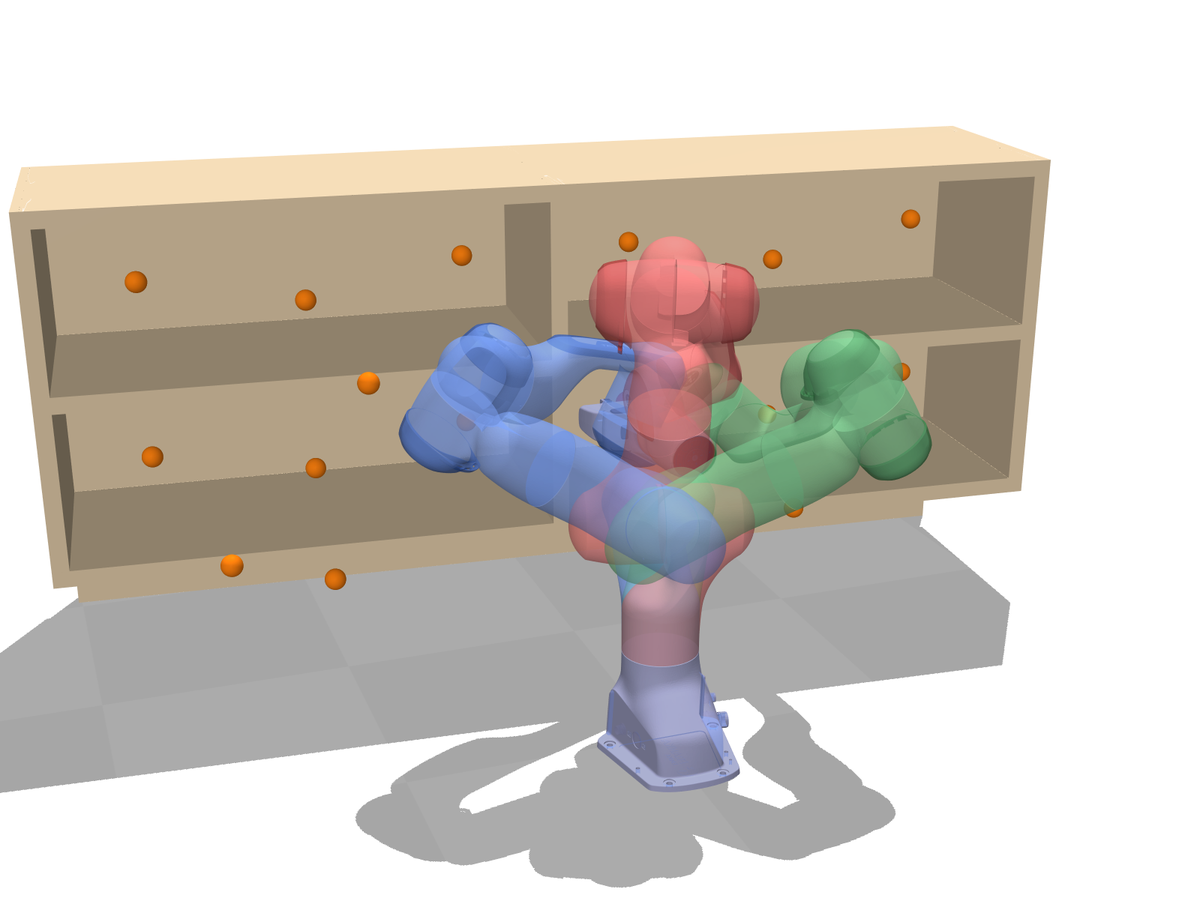}};
\draw[black!22,line width=.45pt,rounded corners=2pt] (0,1.18) rectangle (2.76,3.3006);
\draw[red!75!black,line width=.7pt] (1.4442327272727273,2.374327272727273) circle (0.08530909090909092);
\node[lab,font=\fontsize{6.5}{7}\selectfont,text=rtCost!90!black,anchor=south east] at (2.4,1.2) {IK solutions at point $i$};
\node[anchor=south west,inner sep=0] at (15.02,1.18) {\includegraphics[width=2.76cm]{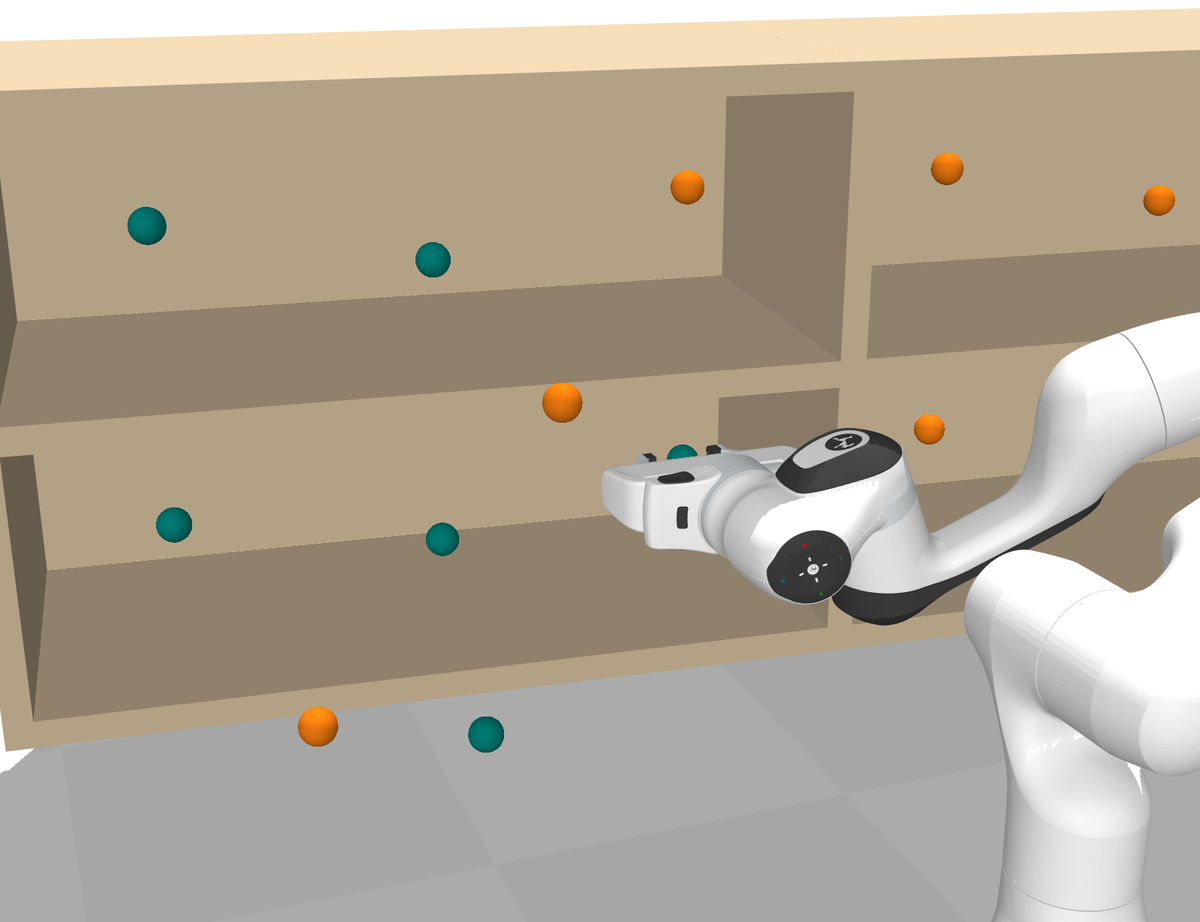}};
\draw[black!22,line width=.45pt,rounded corners=2pt] (15.02,1.18) rectangle (17.78,3.3006);
\draw[->,teal!80!black,line width=.65pt,shorten <=1pt,shorten >=1.2pt] (15.415432727272727,2.6382836363636364)--(15.358225454545455,2.7818036363636365);
\draw[->,teal!80!black,line width=.65pt,shorten <=1pt,shorten >=1.2pt] (15.358225454545455,2.7818036363636365)--(15.420450909090908,2.0943127272727273);
\draw[->,teal!80!black,line width=.65pt,shorten <=1pt,shorten >=1.2pt] (15.420450909090908,2.0943127272727273)--(16.015607272727273,2.70352);
\draw[->,teal!80!black,line width=.65pt,shorten <=1pt,shorten >=1.2pt] (16.015607272727273,2.70352)--(16.037687272727272,2.0601890909090907);
\draw[->,teal!80!black,line width=.65pt,shorten <=1pt,shorten >=1.2pt] (16.037687272727272,2.0601890909090907)--(16.138050909090907,1.6115636363636363);
\draw[->,teal!80!black,line width=.65pt,shorten <=1pt,shorten >=1.2pt] (16.138050909090907,1.6115636363636363)--(16.58968727272727,2.2418472727272727);
\draw[teal!80!black,densely dashed,line width=.5pt] (16.58968727272727,2.2418472727272727)--(16.31368727272727,2.375330909090909);
\draw[teal!80!black,densely dashed,line width=.5pt] (16.58968727272727,2.2418472727272727)--(15.751650909090909,1.629629090909091);
\draw[teal!80!black,densely dashed,line width=.5pt] (16.58968727272727,2.2418472727272727)--(16.600727272727273,2.8711272727272728);
\node[title] (intitle) at (1.38,3.54) {Targets ($\mathcal{T}$) + IK solutions ($\mathcal{Q}$)};
\node[title] (outtitle) at (16.4,3.54) {RTSP tour};

\node[lab] (qpair) at (4.0,3.95) {$\mathbf q_{\mathrm{pair}}$};
\node[lab] (cloudsource) at (5.82,3.95) {$X_{\mathrm{scene}}$};
\node[block] (qenc) at (4.0,2.88) {Start--Goal\\Encoder};
\node[block] (pn) at (5.82,2.88) {PointNet++\\Encoder};
\node[block,text width=2.10cm] (det) at (4.91,1.83) {Detour Predictor\\$p$, $m$};
\node[block,text width=2.10cm] (cost) at (4.91,0.89) {Path Cost\\$=d_0+p\,m$};
\node[emb,text width=2.95cm] (semb) at (9.18,3.00) {Scene-aware\\Input Embedding};
\node[block,text width=1.70cm] (sab) at (8.13,2.13) {Intra-Set\\Refinement};
\node[block,text width=1.70cm] (isab) at (10.23,2.13) {Inter-Set\\Interaction};
\node[block,text width=2.95cm] (sel) at (9.18,1.38) {Configuration Selection};
\node[block,text width=2.95cm] (selected) at (9.18,0.70) {Selected Configs $\mathcal Q^{\mathrm{sel}}$};
\node[emb,text width=2.15cm] (remb) at (13.06,3.00) {Scene-aware\\Input Embedding};
\node[block,text width=2.15cm] (renc) at (13.06,2.15) {Encoding Stage};
\node[block,text width=2.15cm] (tour) at (13.06,0.70) {Predicted\\Sequence $\tau$};
\node[block,text width=2.15cm] (dec) at (13.06,1.45) {Decoding Stage};
\draw[arr] (qpair.south)--(qenc.north);
\draw[arr] (cloudsource.south)--(pn.north);
\draw[arr] (qenc.south)--([xshift=-5mm]det.north);
\draw[arr] (pn.south)--([xshift=5mm]det.north);
\draw[arr] (det)--(cost);
\draw[arr] (8.0,4.25)--(8.15,4.25)--([xshift=-10.3mm]semb.north);
\draw[arr] (13.10,4.25)--(13.38,4.25)--([xshift=3.2mm]remb.north);
\node[lab] (tbus) at (13.1,4.25) {$\mathcal T$};
\node[lab] (tqbus) at (7.7,4.25) {$\mathcal T,\mathcal Q$};
\draw[arr] ([xshift=-10.5mm]semb.south)--(sab.north);
\draw[arr] (sab)--(isab);
\draw[arr] (isab.south)--([xshift=10.5mm]sel.north);
\draw[arr] (sel)--(selected);
\draw[arr] (selected.east)--(11.48,0.70)--(11.48,3.00)--(remb.west);
\draw[arr] (remb)--(renc);
\draw[arr] (renc)--(dec);
\draw[arr] (dec)--(tour);
\draw[scene] (pn.east)--(6.84,2.88)--(6.84,3.7)--(12.73,3.7)--([xshift=-3.3mm]remb.north);
\draw[scene] (8.85,3.7)--([xshift=-3.3mm]semb.north);
\node[lab,text=rtScene] (esc) at (10.15,3.7) {Shared $e_{\mathrm{scene}}$};
\node[anchor=south west,inner sep=1.2pt,draw=black!20,rounded corners=1pt] at (.18,0.06) {\includegraphics[width=.91cm]{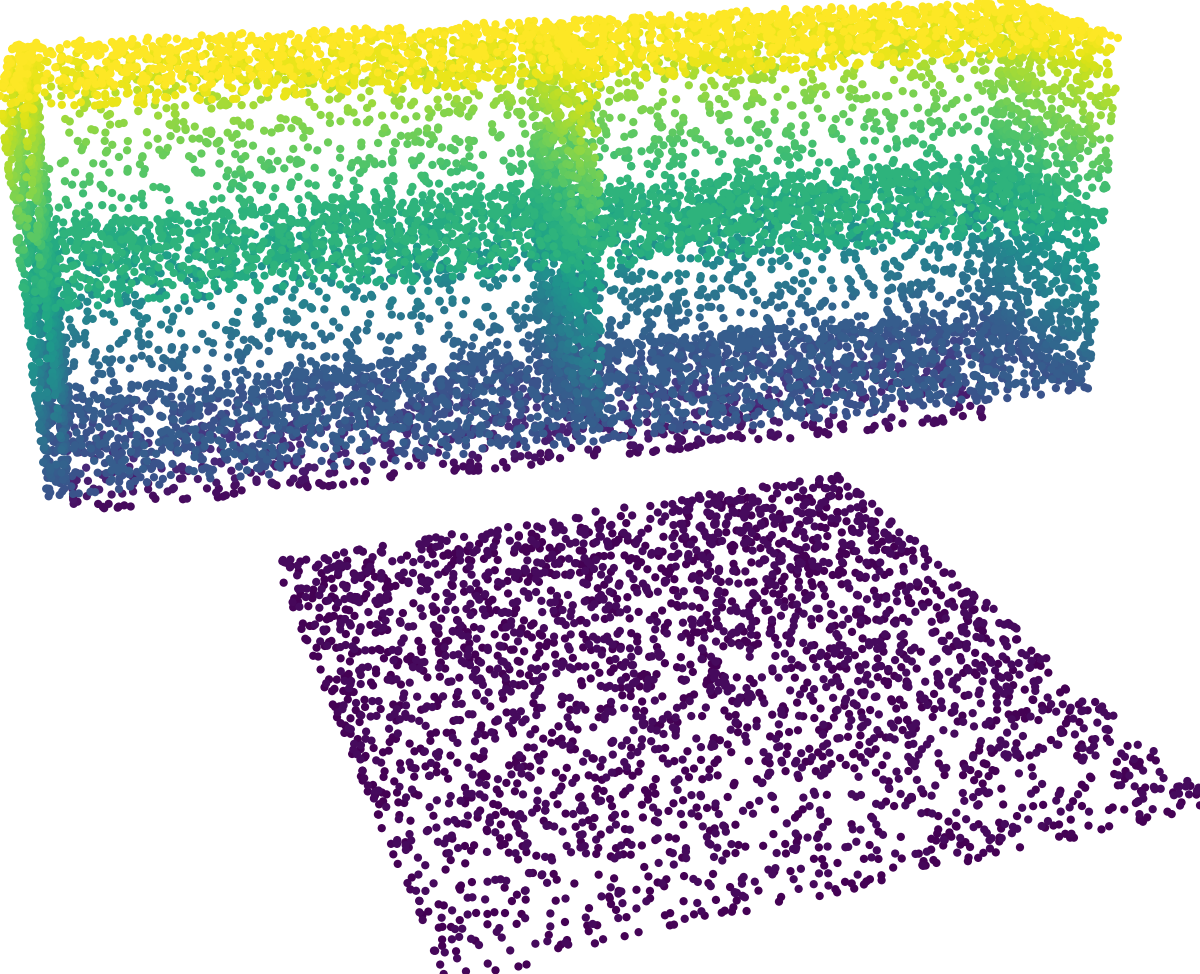}};
\node[lab,align=center] (cloudlab) at (1.95,0.51) {Scene point \\ cloud\\$X_{\mathrm{scene}}$};
\node[lab,font=\sffamily\fontsize{6.4}{7}\selectfont] (outlegend) at (16.4,0.83) {\textcolor{teal!80!black}{\rule{4pt}{4pt}} visited\quad\textcolor{orange!90!black}{\rule{4pt}{4pt}} remaining};
\draw[flow] (tour.east)--(14.76,0.70)--(14.76,2.24)--(15.02,2.24);
\node[lab] (taulab) at (14.78,1.35) {$\tau$};
\draw[query] (tour.west)--(11.56,.70)--(11.56,-.40)--(4.91,-0.4)--(4.91,-0.1);
\node[lab,text=rtQuery] (querylabel) at (9.0,-0.4) {Reward query};
\draw[reward] (6.72,0.28)--(6.84,0.28)--(6.84,-0.7)--(13.30,-0.7)--(13.30,-0.1);
\draw[reward,preaction={draw=white,line width=2.2pt}] (10.15,-0.7)--(10.15,-0.1);
\node[lab,text=rtCost!90!black] (rewardlab) at (10.25,-0.7) {Path-cost rewards for training $\pi_\phi$ and $\pi_\theta$};
\end{tikzpicture}
\vspace{-0.3cm}
\caption{\scriptsize The Robotic Task Sequencing Problem (RTSP) jointly determines the order in which target poses are visited and one feasible inverse-kinematics (IK) solution per pose, minimizing the total length of collision-free joint-space motions between visits. RTSP-Net addresses these coupled decisions through three components. The pre-trained Neural Cost Model $f_c$ (red) encodes the scene point cloud $X_{\text{scene}}$ and start--goal configuration pairs to predict detour probability $p$ and conditional detour length $m$. A detour is the additional travel beyond the straight-line distance $d_0$ required to avoid obstacles; the estimated path cost is $d_0+pm$. The PointNet++ scene embedding from the cost model conditions both downstream modules (dashed blue). The Configuration Selection Module $\pi_\theta$ (green) uses a Set-Transformer~\cite{lee2019set} to map targets $\mathcal T$ and IK sets $\mathcal Q$ to selected configurations
$\mathcal Q^{\text{sel}}$. The Routing Network $\pi_\phi$ (orange) encodes $\mathcal T$ and $\mathcal Q^{\text{sel}}$, then autoregressively predicts the visiting sequence $\tau$.
Dashed purple paths denote reward queries to the frozen $f_c$; dashed red paths carry its path-cost rewards for training both policies.}
\label{fig:architecture}
\vspace{-0.25in}
\end{figure*}
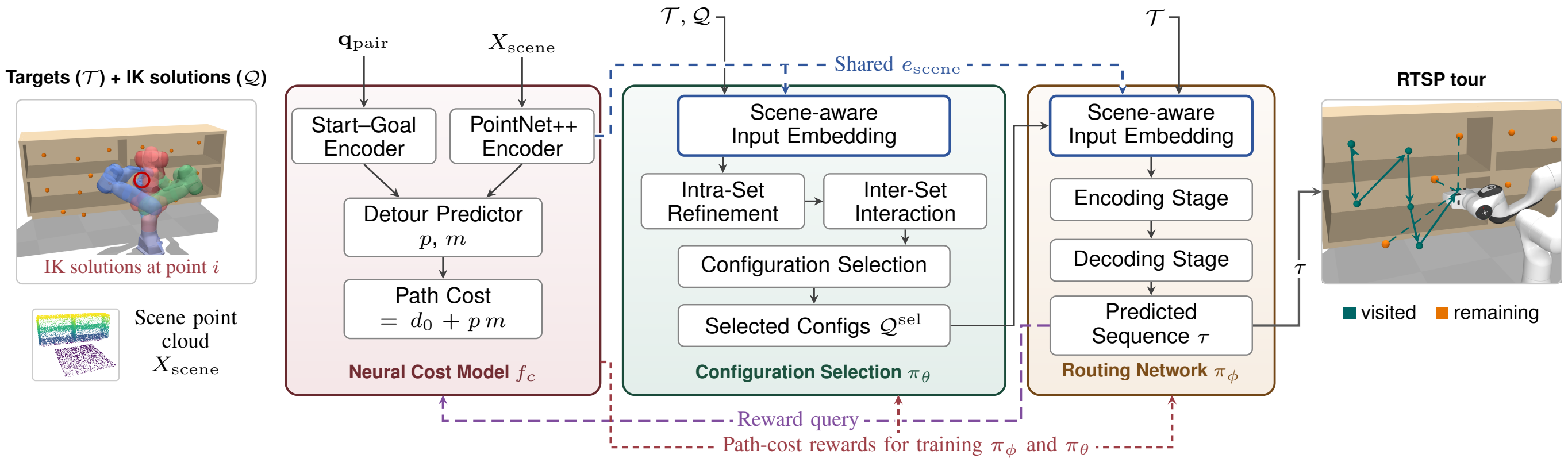

\vspace{-0.23cm}
\subsection{RTSP Problem Formulation}


An instance of RTSP is defined as $\mathrm{r} = \{\mathcal{T}, \mathcal{Q}\}$, where the set of $N$ targets is $\mathcal{T} = \{t_i\}_{i=1}^N$. Each target $t_i \in \mathbb{R}^6$ is a 6D vector that specifies the Cartesian position $(x,y,z)$ and the orientation $(\text{roll}, \text{pitch}, \text{yaw})$. The task sequence $\tau$ is an ordered subset of $\mathcal{T}$ that the robot must visit, beginning and ending at a designated home target $t_1 \in \mathcal{T}$.
\par
To define $\mathcal{Q}$, let $\mathcal{C}$ be the configuration space of the robot with $n_{\text{rob}}$ degrees of freedom (DoF). 
The set of configurations in collision with obstacles is $\mathcal{C}_{\text{obs}} \subset \mathcal{C}$, 
and the collision-free space is $\mathcal{C}_{\text{free}} = \mathcal{C} \setminus \mathcal{C}_{\text{obs}}$. 
For each target $t_i$, we define a candidate set of feasible IK solutions, denoted as
$Q_i \subset \mathcal{C}_{\text{free}}$. Each set $Q_i$ contains $K$ 
candidate joint configurations, where each configuration is an 
$n_{\text{rob}}$-dimensional vector, so $Q_i \in \mathbb{R}^{K \times n_{\text{rob}}}$. 
The collection of all such sets is $\mathcal{Q} = \{Q_i\}_{i=1}^N$, 
with $q_{\text{home}} \in \mathcal{C}_{\text{free}}$ denoting the configuration of the home pose.
\par
The RTSP requires determining both a configuration assignment $\eta$ and an optimal visiting sequence $\tau$ to minimize the total travel cost. We define $\eta = [\eta_1, \eta_2, \dots, \eta_N]$ as an assignment vector where each index $\eta_i \in \{1, \dots, K\}$ selects exactly one configuration from the corresponding candidate set $Q_i$. This mapping yields a set of selected configurations:
\begin{equation}
    \mathcal{Q}^{\text{sel}} = \{q_{i, \eta_i} \mid i=1, \dots, N\}.
\end{equation} \normalsize
The target $t_1$ is designated as the "home" pose (or depot), with its configuration typically fixed to the robot's starting joint state: $Q_1 = \{q_{\text{home}}\}$, implying $\eta_1 = 1$. 

In conjunction with the configuration selection, a permutation $\tau = (\tau_{[1]}, \tau_{[2]}, \dots, \tau_{[N+1]})$ of the target indices $\{1, \dots, N\}$ must be determined to represent the visiting order. This sequence is subject to the boundary constraints that the tour must start and end at the home pose: $\tau_{[1]} = \tau_{[N+1]} = 1$. 

The objective of the RTSP is to find the joint assignment $\eta$ and the permutation $\tau$ that minimize the total transition cost across the sequence:
\begin{equation}\label{eq:pl}
    \min_{\tau, \eta} \quad \mathcal{L}(\tau, \eta) = \sum_{j=1}^{N} f(q_{\tau_{[j]}, \eta_{\tau_{[j]}}}, q_{\tau_{[j+1]}, \eta_{\tau_{[j+1]}}}),
\end{equation} \normalsize

where $f(q_a,q_b)$ denotes the joint-space length of a collision-free path between configurations $q_a$ and $q_b$. We refer to this individual transition cost as path length and to their sum $\mathcal{L}(\tau,\eta)$, including travel from and back to home, as sequence length. Once $\tau$ and $\eta$ are selected, a motion planner generates the connecting paths in the sequence.

\vspace{-0.2cm}
\section{Proposed Method} \label{sec:method}
\vspace{-0.1cm}

{In RTSP, configuration selection and routing are coupled because the selected IK solutions determine the transition costs. For a given RTSP problem, Eq.~\eqref{eq:pl} admits the nested decomposition:}
\begin{equation}
\label{eq:rtsp_decomposition}
{V(\eta)=\min_{\tau}\mathcal{L}(\tau,\eta),
\quad \eta^\star\in\arg\min_{\eta}V(\eta).}
\end{equation}
{where $V(\eta)$ is the minimum sequence length for a fixed configuration assignment $\eta$, subject to the feasibility and depot constraints defined above.}

RTSP-Net approximates this decomposition through hierarchical reinforcement learning~\cite{klissarov2025discovering}, with a Configuration Selection Module (selector) $\pi_\theta$, a Routing Network (router) $\pi_\phi$, and a pre-trained Neural Cost Model $f_c$ (Fig.~\ref{fig:architecture}). At inference, $\pi_\theta$ selects the configuration assignment $\eta$, and $\pi_\phi$ constructs the visiting sequence $\tau$. During training, the router is learned first and then frozen. The selector is subsequently trained using the predicted costs of complete sequences generated by this fixed router as a surrogate for $V(\eta)$. A separate motion-planning pipeline generates and collision-checks the connecting paths. Replacing $f$ in Eq.~\ref{eq:pl} with the neural cost estimate $f_c$ gives the predicted sequence cost $\widehat{\mathcal{L}}(\tau,\eta)$, which is used to compute training rewards.

Throughout this section, $\mathrm{FF}(\cdot)$ denotes feed-forward layers, and $\mathrm{MHA}(\text{query},\text{key},\text{value})$ denotes multi-head attention~\cite{vaswani2017attention}. Feature-wise Linear Modulation (FiLM)~\cite{dumoulin2018feature} conditions a feature $x$ on an embedding $e$ through $\mathrm{FiLM}(x,e)=\gamma(e)\odot x+\beta(e)$, where $\gamma$ and $\beta$ are learned linear projections and $\odot$ denotes element-wise multiplication. Finally, $\Vert$ denotes feature concatenation.
\vspace{-0.4cm}

\subsection{Neural Cost Model}
\label{sec:cost_model}

When obstacles block the straight-line path between two configurations, the robot must take a detour to avoid them. The detour length is the extra distance travelled along a collision-free path compared with the straight-line joint-space distance $d_0=\|q_{\text{goal}}-q_{\text{start}}\|_2$. The cost predictor $f_c$ learns whether a detour occurs and how much additional travel it involves, then adds the predicted detour to $d_0$.

The cost model takes the scene point cloud $X_{\text{scene}}$ and a configuration pair $\mathbf{q}_{\text{pair}}=[q_{\text{start}},q_{\text{goal}}]$ as input. A PointNet++ backbone~\cite{qi2017pointnet++} extracts a scene embedding $e_{\text{scene}}$, which is fused with the projected joint-space configurations to form a latent representation $h_{\text{cost}}=\mathrm{FF}([e_{\text{scene}}\Vert\mathrm{FF}(\mathbf{q}_{\text{pair}})])$. A two-output head predicts the detour probability $p$ and the expected additional length $m$ when a detour occurs, using sigmoid and softplus activations, respectively. The estimated path cost is:

\begin{equation}
f_c(q_{\text{start}},q_{\text{goal}};X_{\text{scene}})
=d_0+p\cdot m.
\end{equation}

For reference path lengths $L_{\text{gt}}$ returned by AIT$^*$~\cite{strub2020adaptively}, the detour target is $\Delta=L_{\text{gt}}-d_0$. We train with equally weighted binary cross-entropy for predicting whether $\Delta>10^{-3}d_0$ and mean squared error between $m$ and $\Delta$, averaged only over pairs satisfying this condition. This separates detour occurrence from magnitude while ensuring that predicted costs are no smaller than $d_0$; identical configurations receive zero cost. During the training of RTSP-Net, $f_c$ is frozen, and the predicted path cost ($d_0 + p\cdot m$) serves as a geometry-aware reward signal.

\vspace{-0.3cm}
\subsection{Configuration Selection Module}

The Configuration Selection Module processes the target poses $\mathcal{T}$, IK candidate sets $\mathcal{Q}$, and scene embedding $e_{\text{scene}}$ to produce an index vector $\eta=[\eta_1,\ldots,\eta_N]$.
This vector selects one configuration $q_{i,\eta_i}$ from each set $Q_i$. Since the IK solutions within a candidate set have no inherent ordering, we employ a Set-Transformer architecture~\cite{lee2019set} to ensure the module is equivariant to the permutation of these inputs. The module performs scene conditioning, intra-set refinement, inter-set interaction, and attention-based selection (Fig.~\ref{fig:architecture}).

\subsubsection{Scene-Aware Input Embedding}
 Unlike the Routing Network, which encodes a single configuration per target, the selection module must process the full collection of candidate sets $\mathcal{Q}=\{Q_i\}_{i=1}^N$. The process starts by generating a compressed scene embedding $h_{\text{scene}}^c=\mathrm{FF}(e_{\text{scene}})$. To prepare the input features, the Cartesian target poses $\mathcal{T}$ (position and orientation) are expanded to match the cardinality of the candidate sets and is denoted by $\mathcal{T}_{\text{exp}}$. These features are projected and enriched with environmental context via FiLM layers:
\begin{align}
h_{\mathcal{T},K}^c
&= \mathrm{FiLM}(\mathrm{FF}(\mathcal{T}_{\text{exp}}),
h_{\text{scene}}^c),\\
h_{\mathcal{Q}}^c
&= \mathrm{FiLM}(\mathrm{FF}(\mathcal{Q}),
h_{\text{scene}}^c).
\end{align}

\subsubsection{Intra-Set Refinement}
The features are fused as
$H_c=\mathrm{FF}([h_{\mathcal{T},K}^c\Vert h_{\mathcal{Q}}^c])$
and partitioned into $N$ sets $H_i\in\mathbb{R}^{K\times d}$,
one for each target. Within each target set, a Set Attention Block~\cite{lee2019set} updates each candidate feature using information from the other candidates. This lets the module represent a configuration in relation to the alternative robot postures available for reaching the same target:
\begin{equation}
\tilde{H}_i=
\mathrm{FF}(\mathrm{MHA}(H_i,H_i,H_i)+H_i).
\end{equation}
Pooling by multi-head attention~\cite{lee2019set} then summarizes the available configurations for each target. A learnable seed $\mathbf{s}\in\mathbb{R}^d$ attends to the refined candidate features to produce a fixed-size vector:
\begin{equation}
r_i=
\mathrm{FF}(
\mathrm{MHA}(\mathbf{s},\tilde{H}_i,\tilde{H}_i)+\mathbf{s}).
\end{equation}
The summary $r_i$ carries information about the target's configuration options to the inter-set interaction layer. The individual features $\tilde{H}_i$ are retained for scoring those candidates in the final selection step.

\subsubsection{Inter-Set Interaction}
A configuration that appears suitable for one target may lead to costly transitions to other targets. Inter-set interaction therefore allows each target's representation to incorporate the configuration options available elsewhere in the task, before the visiting order is determined. We combine scene and home-configuration features as $c_{\text{inst}}=\mathrm{FF}([h_{\text{scene}}^c\Vert\mathrm{FF}(q_{\text{home}})])$ and add this context to each target summary, forming $W=\{r_i+c_{\text{inst}}\}_{i=1}^N$. Induced Set Attention Blocks~\cite{lee2019set} exchange information across these summaries through $M$ learnable inducing points $I\in\mathbb{R}^{M\times d}$. The inducing points first attend to all target summaries to form $H_{\text{s}}$; each target then attends to this shared representation:
\begin{align}
H_{\text{s}}
&= \mathrm{MHA}(I,W,W),\\
Z &= \mathrm{FF}(
\mathrm{MHA}(W,H_{\text{s}},H_{\text{s}})+W).
\end{align}
The inducing points are learned latent vectors, rather than robot configurations. They allow information to pass between targets without directly attending over every target pair, reducing the number of attention interactions from $O(N^2)$ to $O(NM)$.

\subsubsection{Configuration Selection}
The final selection step combines the task context in $z_i\in Z$ with the individual candidate features in $\tilde{H}_i$. Using $z_i$ as a query and the candidate features as keys, we compute
\begin{equation}
\alpha_{i,k}
=\frac{z_i^\top\tilde{h}_{i,k}}{\sqrt{d}},
\qquad k\in\{1,\ldots,K\},
\end{equation}
where $\tilde{h}_{i,k}$ is the feature of candidate $k$ for target $i$, and $d$ is the feature dimension. A softmax converts these logits into selection probabilities:
\begin{equation}
\pi_\theta(\eta_i=k\mid\mathcal{T},\mathcal{Q},e_{\text{scene}})
=[\mathrm{Softmax}(\alpha_i)]_k.
\end{equation}
Each candidate is therefore scored using both its within-target representation and information about the other targets, scene, and home configuration. During training, configurations are sampled from these distributions to explore different assignments. At inference, we select $\eta_i=\arg\max_k\alpha_{i,k}$ for each target, forming $\mathcal{Q}^{\text{sel}}$ for the routing policy.
\vspace{-0.3cm}
\subsection{Routing Network}
The Routing Network $\pi_\phi$ constructs a visiting sequence from the target poses $\mathcal{T}$, selected configurations $\mathcal{Q}^{\text{sel}}$, and scene embedding $e_{\text{scene}}$. For manipulator routing, transition costs depend on the selected joint configurations and surrounding obstacles, so target positions alone provide incomplete information. We adapt Pointerformer~\cite{jin2023pointerformer} to incorporate these inputs and train the policy to reduce predicted sequence costs (Fig.~\ref{fig:architecture}).

\subsubsection{Scene-Aware Input Embedding}
We first compress the scene embedding as $h_{\text{scene}}=\mathrm{FF}(e_{\text{scene}})$. Target poses and selected configurations are projected separately and conditioned on this embedding through FiLM:
\begin{align}
h_{\mathcal{T}}^r
&= \mathrm{FiLM}(\mathrm{FF}(\mathcal{T}),h_{\text{scene}}),\\
h_{\mathcal{Q}^{\text{sel}}}^r
&= \mathrm{FiLM}(\mathrm{FF}(\mathcal{Q}^{\text{sel}}),
h_{\text{scene}}).
\end{align}
The pose features describe where and how the end-effector must reach each target, while the configuration features describe the corresponding robot posture. FiLM allows these representations to vary with the scene, providing environmental context for routing decisions.

\subsubsection{Encoding Stage}
The conditioned features are fused as $H'=\mathrm{FF}([h_{\mathcal{T}}^r\Vert h_{\mathcal{Q}^{\text{sel}}}^r])$ and processed by a memory-efficient transformer encoder~\cite{jin2023pointerformer}, producing $H_{\mathrm{joint}}=\{h_i\}_{i=1}^N$. Through attention, each target embedding incorporates information about the poses and configurations of other targets. This provides the decoder with representations of targets in the context of the full routing problem.

\subsubsection{Decoding Stage}
The autoregressive decoder builds the sequence by selecting one unvisited target at a time. Each decision depends on the current partial sequence through a context vector $h_l^{\text{enh}}\in\mathbb{R}^d$, formed from four signals:
\begin{equation}
h_l^{\text{enh}}
=h_{\text{first}}+h_{\text{last}}
+h_{\text{graph}}+h_{\text{visited}}.
\end{equation}
The home embedding $h_{\text{first}}=\mathrm{FF}(h_{\tau_{[1]}})$ identifies the configuration to which the robot must eventually return. The previous-target embedding $h_{\text{last}}=\mathrm{FF}(h_{\tau_{[l-1]}})$ identifies the current endpoint of the partial sequence. The instance summary $h_{\text{graph}}=\mathrm{FF}(\frac{1}{N}\sum_{i=1}^N h_i)$ provides context about the full target set, while $h_{\text{visited}}=\mathrm{FF}(\frac{1}{|\mathcal{V}_l|}\sum_{i\in\mathcal{V}_l}h_i)$ summarizes progress through the sequence. Here, $\mathcal{V}_l$ contains the already visited targets, including the initial home visit.

While Pointerformer~\cite{jin2023pointerformer} uses Euclidean distances between cities, we incorporate predicted scene-dependent transition costs:
\begin{equation}
u_{l,j}
=\frac{(W_qh_l^{\text{enh}})^\top(W_kh_j)}{\sqrt{d_k}}
-\lambda_r f_c(q_{\tau_{[l-1]}},q_j).
\end{equation}
Here, $q_j$ denotes the selected configuration for target $j$, and $W_q,W_k\in\mathbb{R}^{d_k\times d}$ project the decoder context and target embedding into a shared feature space. The dot-product term scores how well a target matches the learned context of the partial sequence. The subtracted cost term discourages transitions with high predicted path lengths, with $\lambda_r$ controlling its influence. Thus, the decoder combines information about the overall task with an explicit estimate of the next transition cost.

We bound the score magnitudes using $\hat{u}_{l,j}=C\tanh(u_{l,j})$, where $C>0$ is a constant. A softmax over the unvisited targets $\mathcal{U}_l$ converts these scores into next-target probabilities and excludes previously visited targets from selection:
\begin{equation}
\label{eq:routing_prob}
{
p(\tau_{[l]}=j\mid\tau_{[<l]})
=\mathrm{Softmax}(\hat{u}_{l,j}),
\quad j\in\mathcal{U}_l.
}
\end{equation}

The probability of a complete sequence is the product of its successive target-selection probabilities:
\begin{equation}
\label{eq:routing_policy}
\pi_\phi(\tau\mid\mathcal{Q}^{\text{sel}},\mathcal{T},e_{\text{scene}})
= \prod_{l\in\mathcal{D}}
p(\tau_{[l]}\mid\tau_{[<l]}).
\end{equation}
Here, $\mathcal{D}$ contains the selection steps after the fixed home start; returning home after visiting all targets is deterministic. During training, sequences are sampled to explore alternative visiting orders. At inference, the router selects the unvisited target with the highest probability at each step.
\vspace{-0.13in}
\subsection{Hierarchical Training Strategy}

The RTSP couples configuration selection and routing, with the number of possible configuration assignments and visiting
orders growing combinatorially with the number of targets. We therefore train the two policies sequentially: first learning
routing across randomly sampled configuration assignments, then training the selector against the fixed router. The selector's reward uses the predicted cost of the resulting complete sequence, allowing configuration choices to be evaluated through their downstream routing outcomes.

In both stages, the frozen neural cost model $f_c$ scores a complete sequence by summing its predicted transition path lengths, including travel from and back to home. The reward is the negative of this predicted sequence cost, so a shorter predicted sequence receives a higher reward.

For each training instance, the policy being trained generates a group of $G$ samples: visiting sequences in Stage~1 and configuration assignments in Stage~2. Their rewards $\{R_1,\ldots,R_G\}$ are used to compute the group-relative advantage:
\begin{equation}
A_g=
\frac{R_g-\mathrm{mean}(R_1,\ldots,R_G)}
{\mathrm{std}(R_1,\ldots,R_G)+\epsilon},
\end{equation}
where $\epsilon>0$ provides numerical stability. A positive advantage indicates a lower predicted sequence cost than the group average. We update the policy using the REINFORCE~\cite{williams1992simple} objective:
\begin{equation}
\mathcal{J}(\psi)
=-\frac{1}{G}\sum_{g=1}^{G}A_g\log\pi_\psi(x^g),
\end{equation}
where $\psi$ denotes the parameters of the policy being trained and $x^g$ is its sampled sequence or configuration assignment. This objective encourages samples with positive advantages and discourages those with negative advantages.

\subsubsection{Stage 1: Routing Policy Training}

We first train the routing policy $\pi_\phi(\tau\mid\mathcal{Q}^{\mathrm{sel}}_{\mathrm{rand}},\mathcal{T},e_{\mathrm{scene}})$. One configuration is sampled uniformly from each candidate set $Q_i$, with the home configuration fixed, to form $\mathcal{Q}^{\mathrm{sel}}_{\mathrm{rand}}$ and its assignment vector $\eta_{\mathrm{rand}}$. For this assignment, the router samples $G$ visiting sequences. Each sequence $\tau^g$ receives the reward $R_g=-\widehat{\mathcal{L}}(\tau^g,\eta_{\mathrm{rand}})$. Comparing these rewards encourages visiting orders with lower predicted costs for the same selected configurations. By training on arbitrary configuration assignments, the routing policy learns to sequence targets robustly with training rewards computed from the learned transition costs.

\subsubsection{Stage 2: Configuration Selection Policy Training}

We then freeze the routing parameters $\phi$ and train the configuration selection policy $\pi_\theta(\eta\mid\mathcal{Q},\mathcal{T},e_{\mathrm{scene}})$. For each instance, the selector samples $G$ configuration assignments. The fixed router converts each assignment $\eta^g$ into a sequence $\tau^g$ using greedy decoding, and the cost model provides the reward $R_g=-\widehat{\mathcal{L}}(\tau^g,\eta^g)$. The resulting group-relative advantages compare assignments through the complete sequences they produce. Only the selector is updated in this stage, encouraging configuration choices that lead to lower predicted sequence costs under the learned router.

\vspace{-0.3cm}
\subsection{Implementation and Dataset Generation}
\label{sec:implementation_details}

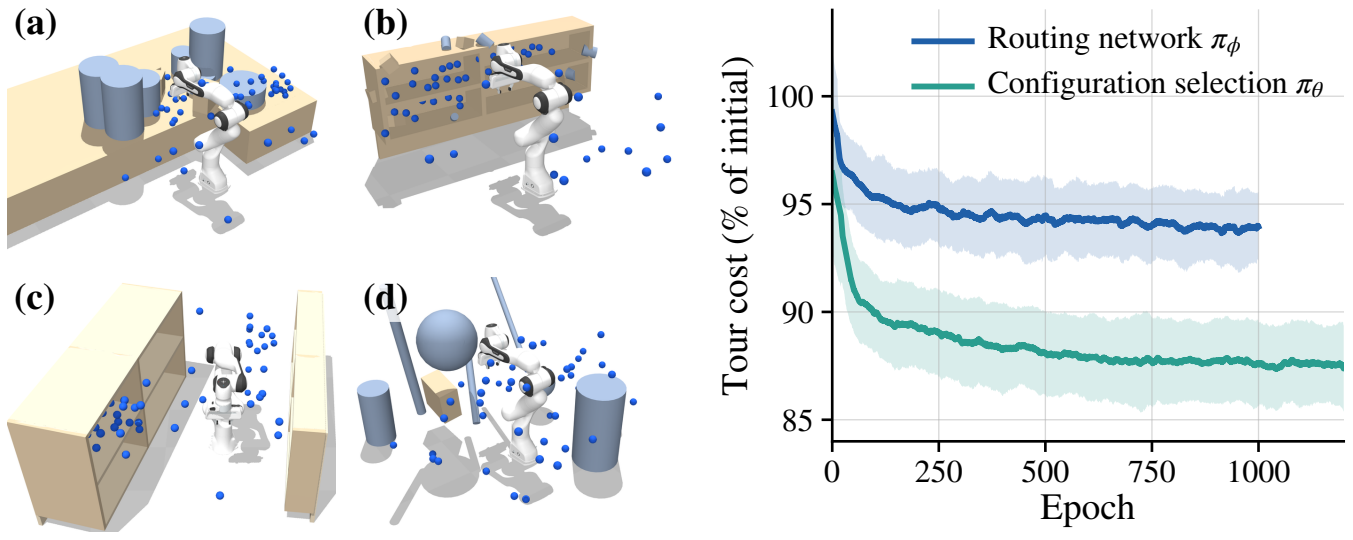
\begin{figure}[t]
  \centering
  \input{figs/fig_envs_2}
  \vspace{-0.2cm}
  \caption{\scriptsize Left: Some RTSP environments visualized; target points in blue. In-distribution environments: (a)~Tabletop, (b)~Cubby; Out-of-distribution environments: (c)~Dual Cubby, (d)~Mixed Random Obstacles. Right: training curves of the routing network $\pi_\phi$ and the configuration selection module $\pi_\theta$ (tour
cost of the sampled training tours relative to epoch 0; shaded: $\pm$1 s.d.).}
  \label{fig:rtsp_envs}
\end{figure}

We train RTSP-Net on six environment types (Fig.~\ref{fig:rtsp_envs}): \textbf{Empty World}, an obstacle-free workspace; \textbf{Tabletop}, with cylinders and cuboids; \textbf{Cubby}, with varying shelf dimensions; and \textbf{Random Bars}, \textbf{Random Spheres}, and \textbf{Random Cylinders}, with randomly oriented primitives. Obstacle scale, placement, and arrangement vary across instances~\cite{fishman2023motion}. In-distribution (ID) tests use held-out test instances from these types. Out-of-distribution (OOD) tests rearrange and reorient familiar primitives into layouts and compositions absent from training: \textbf{Dual Cubby}, with the robot between two cubbies; \textbf{Multi-Table}, with multiple surrounding tables; and \textbf{Mixed Random Obstacle}, combining different primitives. All OOD evaluation uses the trained models without retraining or fine-tuning.

All simulations use PyBullet~\cite{coumans2016pybullet}. For each training environment type, we generate $1{,}350$ training and $150$ test instances, each with up to $500$ target poses. Each pose specifies a position $(x,y,z)$ and an orientation (roll, pitch, yaw), both of which constrain IK. Positions are sampled around the robot and kept only if a collision-free IK solution exists; in Tabletop and Cubby, about half lie on table surfaces or inside shelf pockets. Orientations follow a top-down family, except for Cubby shelf-pocket targets, which use horizontal approaches with the gripper upright. We compute collision-free IK solutions with IKFast~\cite{diankov2010automated} and use $k$-means clustering to form a candidate set $Q_i$ of up to $K=40$ representatives per target, balancing configuration diversity and computational cost.

\vspace{-0.2cm}
\subsection{Training Protocols}

RTSP-Net is trained in three sequential stages. For obstacle-rich environments, the workspace scene is represented as a $2048\times3$ point cloud and processed by the PointNet++ backbone. Fig.~\ref{fig:rtsp_envs} shows the
training curves for router and selector policies.

\subsubsection{Neural Cost Model Training}
The cost dataset contains $600{,}000$ configuration pairs, split into $500{,}000$ training and $100{,}000$ test pairs from the ID train instances described in Sec.~\ref{sec:implementation_details}. Reference path lengths are obtained using AIT$^*$~\cite{strub2020adaptively} with a $30$-second timeout per planning problem and used identical planner parameters across environments. We train $f_c$ for $50$ epochs with a batch size of $64$ using an equally weighted sum of binary cross-entropy for detour occurrence and mean squared error for detour length.

\subsubsection{Routing Network Training}
The routing policy $\pi_\phi$ is trained using REINFORCE for $500$ epochs with a batch size of $24$ on instances containing $N=125$ targets. For each training instance, we sample one configuration uniformly from each candidate set $Q_i$ to form $\mathcal{Q}^{\text{sel}}$. The router then samples visiting sequences for this assignment. This exposes it to different configuration choices without relying on a trained selector. Each sequence receives a reward equal to the negative sum of its expected transition costs, estimated by the frozen neural cost model $f_c$. 

\subsubsection{Configuration Selection Module Training}
With $f_c$ and the routing parameters $\phi$ fixed, we train $\pi_\theta$ for $2{,}000$ epochs with a batch size of $40$, using $N=125$ targets and $K=40$ candidates per target. For each sampled configuration assignment, the fixed router constructs a visiting sequence by greedy decoding. Its negative predicted sequence cost provides the reward, from which the group-relative advantage $A_g$ is computed. This trains the selector to choose configurations based on the cost of the resulting complete sequence, accounting for their effect on routing. {Fine-tuning the router again on configurations by trained selector only produced negligible gains.}

\section{Experimental Results}
\label{sec:exps}

We compare RTSP-Net with CTSP~\cite{wong2020novel}, its neural-cost variant CTSP-NC, and HAP-based sequencing~\cite{sukkar2025multi}. We also evaluate cost-model accuracy, component contributions through ablations, and hardware performance. Prior learning methods either omit multiple IK choices~\cite{li2024synchronized} or assume obstacle-free workspaces and require retraining for each problem size~\cite{dong2023optimizing}, limiting direct comparison with the RTSP considered here. All experiments use a 7-DoF Franka Emika Panda~\cite{haddadin2022franka}.

\vspace{-0.3cm}
\subsection{Evaluation Setup}
\label{sec:setup}

We use the environments defined in Sec.~\ref{sec:implementation_details}. Within each sequencing comparison, all methods receive identical scenes, target poses, IK candidate sets, and home configurations. Cost-model comparisons likewise use identical start--goal configuration pairs. All sequences start and end at home. The connecting paths in all tests are generated using a common planning pipeline: AIT$^*$~\cite{strub2020adaptively} with a $30$~s timeout. For each resulting sequence, we report the {RTSP sequence length} $\mathcal{L}(\tau,\eta)$ (Eq.~\ref{eq:pl}) in radians, computed by summing Euclidean joint-space distances between successive waypoints.  Sequence-generation time measures configuration selection and routing, excluding motion planning. Execution-time estimates for the complete planned trajectory follow similar trends to sequence length and are reported on the project website.
\vspace{-0.3cm}
\subsection{Solution Quality and Computational Efficiency}
\label{sec:sim_results}

We compare RTSP-Net with CTSP~\cite{wong2020novel}, which uses joint-space Euclidean distances for clustering, configuration selection, and tour construction. To assess the effect of learned costs, we introduce CTSP-NC, which uses the same neural cost model as RTSP-Net for configuration selection and every tour-construction step, including routing between and within clusters and choosing their entry and exit configurations. Both baselines retain CTSP's heuristic selection and routing algorithms. We evaluate $15$ instances from each of the six ID and three OOD environments (Sec.~\ref{sec:implementation_details}) at $N\in\{50,100,150,250,500\}$ targets.

\begin{table}[t]
\centering
\caption{\scriptsize{RTSP sequence length (rad, mean $\pm$ standard deviation). Bold marks the lowest mean; RTSP-Net outperforms CTSP and CTSP-NC. $^\dagger$ : OOD}}
\label{tab:results_full}
\scriptsize
\setlength{\tabcolsep}{0.5pt}
\renewcommand{\arraystretch}{1.02}
\begin{tabular*}{\columnwidth}{@{\extracolsep{\fill}}lccccc@{}}
\hline
Method & $N=50$ & $100$ & $150$ & $250$ & $500$ \\
\hline
\multicolumn{6}{l}{\textit{Cubby}} \\
CTSP
& $95.7\!\pm\!8.1$ & $154.9\!\pm\!9.1$ & $211.2\!\pm\!15.1$ & $356.2\!\pm\!52.0$ & $579.5\!\pm\!72.8$ \\
CTSP-NC
& $86.7\!\pm\!11.2$ & $134.5\!\pm\!14.0$ & $182.5\!\pm\!20.2$ & $321.3\!\pm\!37.5$ & $533.0\!\pm\!60.1$ \\
RTSP-Net
& $\mathbf{72.3}\!\pm\!12.2$ & $\mathbf{121.1}\!\pm\!22.2$ & $\mathbf{153.2}\!\pm\!22.0$ & $\mathbf{273.6}\!\pm\!23.8$ & $\mathbf{475.3}\!\pm\!57.9$ \\
\hline
\multicolumn{6}{l}{\textit{Random Bars}} \\
CTSP
& $103.8\!\pm\!15.8$ & $167.0\!\pm\!39.0$ & $236.2\!\pm\!43.0$ & $323.2\!\pm\!29.2$ & $546.6\!\pm\!52.5$ \\
CTSP-NC
& $96.6\!\pm\!14.9$ & $160.2\!\pm\!24.2$ & $222.4\!\pm\!45.5$ & $317.1\!\pm\!37.9$ & $534.7\!\pm\!55.4$ \\
RTSP-Net
& $\mathbf{91.1}\!\pm\!20.3$ & $\mathbf{147.5}\!\pm\!23.8$ & $\mathbf{205.0}\!\pm\!39.9$ & $\mathbf{298.1}\!\pm\!32.7$ & $\mathbf{514.9}\!\pm\!47.9$ \\
\hline
\multicolumn{6}{l}{\textit{Random Cylinders}} \\
CTSP
& $85.9\!\pm\!3.2$ & $139.6\!\pm\!8.2$ & $192.5\!\pm\!10.2$ & $281.8\!\pm\!20.7$ & $474.9\!\pm\!19.0$ \\
CTSP-NC
& $80.8\!\pm\!3.2$ & $135.8\!\pm\!4.6$ & $182.0\!\pm\!6.2$ & $267.5\!\pm\!13.6$ & $464.2\!\pm\!12.5$ \\
RTSP-Net
& $\mathbf{77.4}\!\pm\!4.9$ & $\mathbf{127.2}\!\pm\!7.8$ & $\mathbf{173.0}\!\pm\!6.3$ & $\mathbf{253.6}\!\pm\!8.4$ & $\mathbf{450.9}\!\pm\!13.4$ \\
\hline
\multicolumn{6}{l}{\textit{Random Spheres}} \\
CTSP
& $89.8\!\pm\!5.2$ & $147.1\!\pm\!6.0$ & $200.4\!\pm\!9.3$ & $290.4\!\pm\!16.1$ & $497.1\!\pm\!23.4$ \\
CTSP-NC
& $84.8\!\pm\!6.1$ & $142.1\!\pm\!5.9$ & $193.0\!\pm\!8.3$ & $284.4\!\pm\!16.1$ & $482.2\!\pm\!24.4$ \\
RTSP-Net
& $\mathbf{79.2}\!\pm\!4.0$ & $\mathbf{130.5}\!\pm\!7.0$ & $\mathbf{178.7}\!\pm\!7.6$ & $\mathbf{265.8}\!\pm\!10.9$ & $\mathbf{463.5}\!\pm\!27.9$ \\
\hline
\multicolumn{6}{l}{\textit{Tabletop}} \\
CTSP
& $71.2\!\pm\!6.3$ & $113.5\!\pm\!7.7$ & $147.5\!\pm\!12.0$ & $248.3\!\pm\!10.5$ & $419.6\!\pm\!27.6$ \\
CTSP-NC
& $68.7\!\pm\!4.7$ & $110.0\!\pm\!7.6$ & $144.1\!\pm\!14.8$ & $235.1\!\pm\!14.7$ & $401.0\!\pm\!26.9$ \\
RTSP-Net
& $\mathbf{62.7}\!\pm\!5.5$ & $\mathbf{100.9}\!\pm\!6.3$ & $\mathbf{131.4}\!\pm\!12.8$ & $\mathbf{221.2}\!\pm\!11.7$ & $\mathbf{383.4}\!\pm\!28.3$ \\
\hline
\multicolumn{6}{l}{\textit{Empty World}} \\
CTSP
& $77.3\!\pm\!4.1$ & $135.4\!\pm\!5.6$ & $182.8\!\pm\!6.4$ & $268.3\!\pm\!12.7$ & $456.2\!\pm\!9.7$ \\
CTSP-NC
& $78.4\!\pm\!4.2$ & $127.9\!\pm\!5.9$ & $175.0\!\pm\!7.3$ & $256.3\!\pm\!9.5$ & $442.2\!\pm\!8.6$ \\
RTSP-Net
& $\mathbf{72.0}\!\pm\!2.5$ & $\mathbf{122.9}\!\pm\!3.6$ & $\mathbf{166.1}\!\pm\!4.5$ & $\mathbf{245.0}\!\pm\!7.1$ & $\mathbf{427.6}\!\pm\!8.1$ \\
\hline
\multicolumn{6}{l}{\textit{Dual Cubby}$^\dagger$} \\
CTSP
& $106.1\!\pm\!15.8$ & $157.7\!\pm\!13.3$ & $203.2\!\pm\!21.7$ & $292.7\!\pm\!27.6$ & $457.3\!\pm\!29.4$ \\
CTSP-NC
& $98.6\!\pm\!17.1$ & $144.8\!\pm\!15.6$ & $190.5\!\pm\!20.1$ & $273.9\!\pm\!20.5$ & $435.7\!\pm\!35.8$ \\
RTSP-Net
& $\mathbf{85.5}\!\pm\!15.3$ & $\mathbf{142.7}\!\pm\!16.8$ & $\mathbf{172.2}\!\pm\!21.8$ & $\mathbf{255.6}\!\pm\!23.1$ & $\mathbf{418.5}\!\pm\!39.6$ \\
\hline
\multicolumn{6}{l}{\textit{Mixed Random Obstacles}$^\dagger$} \\
CTSP
& $97.6\!\pm\!11.7$ & $171.4\!\pm\!23.8$ & $223.6\!\pm\!30.8$ & $336.5\!\pm\!39.5$ & $558.5\!\pm\!53.7$ \\
CTSP-NC
& $96.5\!\pm\!11.6$ & $162.7\!\pm\!16.6$ & $210.8\!\pm\!21.1$ & $322.0\!\pm\!44.6$ & $534.3\!\pm\!39.7$ \\
RTSP-Net
& $\mathbf{87.0}\!\pm\!11.2$ & $\mathbf{149.3}\!\pm\!13.7$ & $\mathbf{196.7}\!\pm\!26.3$ & $\mathbf{305.9}\!\pm\!38.4$ & $\mathbf{512.3}\!\pm\!45.6$ \\
\hline
\multicolumn{6}{l}{\textit{Multi-Table}$^\dagger$} \\
CTSP
& $85.8\!\pm\!7.0$ & $139.4\!\pm\!7.2$ & $191.0\!\pm\!12.1$ & $280.5\!\pm\!15.3$ & $465.7\!\pm\!24.9$ \\
CTSP-NC
& $82.3\!\pm\!6.3$ & $132.3\!\pm\!8.8$ & $180.7\!\pm\!14.4$ & $264.8\!\pm\!14.7$ & $447.6\!\pm\!24.6$ \\
RTSP-Net
& $\mathbf{72.3}\!\pm\!6.0$ & $\mathbf{119.0}\!\pm\!7.7$ & $\mathbf{175.4}\!\pm\!14.2$ & $\mathbf{252.5}\!\pm\!11.2$ & $\mathbf{430.5}\!\pm\!27.9$ \\
\hline
\end{tabular*}
\end{table}


RTSP-Net achieves the lowest mean sequence length in every environment--target-count combination (Table~\ref{tab:results_full}), with statistically significant improvements over both baselines at the environment level. Mean reductions relative to CTSP are $11.61\%$ and $11.52\%$ in ID and OOD environments respectively. Mean reductions relative to CTSP-NC, are $7.13\%$ in ID and $6.73\%$ in OOD environments. Significance is assessed using two-sided Wilcoxon signed-rank tests~\cite{woolson2007wilcoxon} on paired relative differences pooled across target counts within each environment, followed by Holm correction~\cite{holm1979simple} across environments separately for each baseline (all adjusted $p\le1.2\times10^{-7}$).

Across environment--target-count combinations, mean reductions relative to CTSP range from $17.8$--$27.2\%$ in Cubby, $5.0$--$13.2\%$ in the remaining ID environments, and $7.6$--$19.4\%$ in OOD environments. Corresponding reductions relative to CTSP-NC are $9.5$--$16.3\%$ in Cubby, $2.9$--$8.8\%$ in the remaining ID environments, and $1.2$--$13.1\%$ in OOD environments.

The greater reductions in sequence length in Cubby and Dual Cubby are consistent with their constrained geometries, where Euclidean distances can underestimate collision-free path lengths. Here neural cost model is a better proxy than Euclidean path costs. In other relatively more open environments, unobstructed connections make Euclidean distance a closer approximation. Relative gains generally decline with target count: denser targets may offer more nearby, unobstructed connections in less constrained regions, while longer sequences may introduce representation bottlenecks~\cite{alanzi2025solving}.
\begin{figure}[t]
\centering
\begin{tikzpicture}
\begin{axis}[
    width=0.98\columnwidth,
    height=3.7cm,
    xlabel={Targets ($N$)},
    ylabel={Time (s)},
    xmin=40, xmax=510,
    ymode=log,
    log basis y={10},
    ymin=0.02, ymax=20,
    xtick={50,100,150,250,500},
    ytick={0.05,0.1,0.5,1,5,10},
    yticklabels={0.05,0.1,0.5,1,5,10},
    label style={font=\scriptsize},
    tick label style={font=\scriptsize},
    ymajorgrids=true,
    grid style={dashed,gray!35},
    every axis plot/.append style={thick,mark size=1.5pt},
    legend style={
        at={(0.5,1.03)},
        anchor=south,
        font=\scriptsize,
        draw=none,
        inner sep=0pt,
        column sep=3pt,
        cells={anchor=west}
    },
    legend columns=2,
    legend image post style={xscale=0.6}
]
  \addplot[color=red,mark=square*,dashed] coordinates {
      (50,0.464) (100,0.637) (150,1.091)
      (250,2.044) (500,10.44)
  };
  \addlegendentry{CTSP (CPU)}
  
  \addplot[color=blue,mark=*,solid] coordinates {
      (50,0.033) (100,0.056) (150,0.080)
      (250,0.127) (500,0.242)
  };  
  \addlegendentry{RTSP-Net (GPU)}
  
  \addplot[color=blue,mark=square*,dashed] coordinates {
      (50,0.104) (100,0.127) (150,0.163)
      (250,0.266) (500,0.620)
  };  
  \addlegendentry{RTSP-Net (CPU)}
  
  \addplot[color=orange!85!black,mark=triangle*,dashed] coordinates {
      (50,0.471) (100,0.581) (150,0.983)
      (250,1.807) (500,9.059)
  };  
  \addlegendentry{CTSP-NC (CPU + GPU)}

  \node[anchor=south east,blue,font=\scriptsize]
      at (axis cs:500,0.4) {$\approx43\times$ GPU speedup
      vs CTSP on CPU};

\end{axis}
\end{tikzpicture}
\vspace{-0.15cm}
\caption{\scriptsize Mean sequence-generation time on a logarithmic scale. CPU: Intel Xeon W-2255; GPU: NVIDIA RTX 3090. CTSP-NC uses CPU search and GPU cost evaluation. CTSP and RTSP-Net use the timing evaluation; CTSP-NC uses the additional evaluation.}
\label{fig:runtime_scaling}
\end{figure}
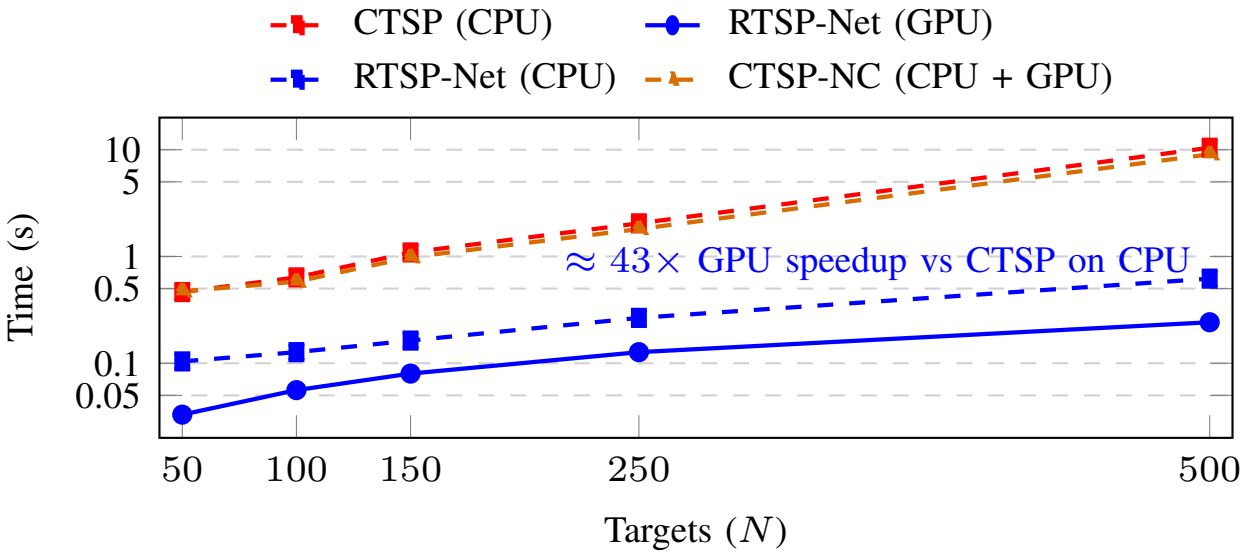

RTSP-Net maintains sub-second configuration selection and routing
on CPU and GPU (Fig.~\ref{fig:runtime_scaling}). At $N=500$,
mean runtimes are $10.44$~s for CTSP and $9.06$~s for CTSP-NC,
against $0.24/0.62$~s for RTSP-Net on GPU/CPU including scene
encoding, giving approximately $43\times/17\times$ speedups over
CTSP. On CPU the fixed scene-encoding cost of about $0.07$~s
dominates for small $N$.

\subsection{{Comparison with HAP-Based Sequencing}}
\label{sec:hap_comparison}

{We implement HAP's decomposition and sequencing from the authors' code and procedure~\cite{sukkar2025multi}, retaining configuration assignment, graph-derived costs, grouped TSPs, and intermediate home visits. We replace its trajectory adaptation with the common AIT$^*$-based path planning. HAP-direct retains the configurations and target order but removes intermediate home visits. OR-Tools receives a total budget of $5$~s per instance, shared across subspaces, with $10$ and $20$~s tested for sensitivity. We evaluate five instances per OOD environment.}

\begin{table}[t]
\centering
\setlength{\abovecaptionskip}{2pt}
\setlength{\belowcaptionskip}{2pt}
\caption{\scriptsize{Mean sequence lengths (rad), averaged equally across three OOD environments. HAP variants use a $5$\,s budget. Lowest means are bold.}}
\label{tab:hap_results}
\scriptsize
\setlength{\tabcolsep}{1.5pt}
\renewcommand{\arraystretch}{0.95}
\begin{tabular*}{\columnwidth}{@{\extracolsep{\fill}}ccccc@{}}
\hline
$N$ & RTSP-Net & CTSP & HAP & HAP-direct \\
\hline
50  & \textbf{83.1}  & 95.7  & 115.4 & 105.3 \\
100 & \textbf{138.5} & 151.1 & 183.0 & 171.2 \\
150 & \textbf{174.8} & 200.2 & 229.4 & 220.6 \\
250 & \textbf{271.5} & 309.1 & 359.3 & 340.6 \\
500 & \textbf{464.2} & 509.7 & 569.9 & 555.3 \\
\hline
\end{tabular*}%
\end{table}

{RTSP-Net achieves the lowest mean sequence length at every target count (Table~\ref{tab:hap_results}), with mean paired reductions of $23.7\%$ and $19.5\%$ relative to HAP and HAP-direct. Removing home revisits shortens HAP's sequences by $5.3\%$, explaining only part of the gap. HAP's subspace-wise routing may restrict connections across groups, whereas RTSP-Net routes over the full target set.}

Increasing HAP's search budget from $5$ to $20$~s reduces its mean sequence-length excess over RTSP-Net from $32.2\%$ to $31.8\%$, an improvement of just $0.4$ percentage points. Its database takes approximately $750$~s per scene to construct, excluding IK computation, and is reused across instances. RTSP-Net reuses its trained policy without building a scene-specific routing database.

\vspace{-0.3cm}
\subsection{{Neural Cost Model Evaluation}}
\label{sec:cost_eval}

{We evaluate approximately $12{,}000$ start--goal planning problems per non-empty environment from unseen scenes across ID and OOD environments. Each planning problem encounters an obstruction in its path. We measure mean absolute
error (MAE) against collision-checked path lengths from the benchmark planner.} {The neural model reduces MAE by $5.0$--$13.4\%$ relative to Euclidean distance in every environment (Table~\ref{tab:cost_eval}), averaging $9.6\%$ with equal environment weighting. On collision-free straight-line paths, Euclidean costs are effectively exact, while neural cost MAE is approximately $0.012$\,rad.}

\begin{table}[t]
\centering
\caption{\scriptsize {MAE (rad) for blocked straight-line paths; lower is better. $^\dagger$: OOD}}
\label{tab:cost_eval}
\scriptsize
\setlength{\tabcolsep}{1pt}
\renewcommand{\arraystretch}{1.05}
{%
\begin{tabular*}{\columnwidth}
{@{\extracolsep{\fill}}lcccccccc@{}}
\hline
Model
& Cubby
& \shortstack{Rand.\\Bars}
& \shortstack{Rand.\\Cyl.}
& \shortstack{Rand.\\Sph.}
& \shortstack{Table-\\top}
& \shortstack{Dual\\Cubby$^\dagger$}
& \shortstack{Mixed\\Obs.$^\dagger$}
& \shortstack{Multi-\\Table$^\dagger$} \\
\hline
Euclidean
& 1.244 & 0.992 & 0.429 & 0.372
& 0.297 & 1.018 & 0.968 & 0.431 \\
Neural
& \textbf{1.121} & \textbf{0.926}
& \textbf{0.378} & \textbf{0.323}
& \textbf{0.260} & \textbf{0.967}
& \textbf{0.899} & \textbf{0.387} \\
\hline
\end{tabular*}%
}
\end{table}

{We also test whether predicted costs identify the
shorter of two planned paths from the same instance. We compare two paths that appear similar under Euclidean
distance (within $10\%$) but have different lengths after
collision avoidance (more than $5\%$ apart). Each percentage difference is calculated using the longer of the two corresponding lengths. At least one straight-line path must be blocked.
Correct ordering assigns the lower predicted cost to the
shorter planned path; predicted ties receive half credit.
Averaged equally across environments, ordering accuracy is
$73.2\%$ for the neural model versus $65.3\%$ for Euclidean
distance. The neural model also achieves higher accuracy
in every environment under additional threshold
combinations, reported on the project website.}

{Despite improving path-length estimation and
ordering relative to Euclidean costs, the model still
underestimates path cost. More comprehensive training data and improved architecture could improve path cost estimates. Nevertheless, predicted neural costs acts as a better cost proxy as shown in ablations.}
\vspace{-0.3cm}
\subsection{Ablation Studies}
\label{sec:ablations}

We compare RTSP-Net with \textbf{w/o Neural Cost}, trained using Euclidean costs without scene embeddings, and two selector substitutions: \textbf{CTSP$^{\mathrm R}$} and \textbf{CTSP-NC$^{\mathrm R}$}. Each of the CTSP variants reuse the configurations selected by its corresponding baseline but replaces the baseline's routing with the frozen RTSP-Net router, using greedy decoding and neural transition costs. The superscript $\mathrm R$ denotes this router replacement; unmarked CTSP and CTSP-NC denote the complete baselines in Sec.~\ref{sec:sim_results}. Evaluation follows the same protocol.

Relative to RTSP-Net, CTSP$^{\mathrm R}$ and CTSP-NC$^{\mathrm R}$ increase mean sequence length by $9.3\%$ and $4.8\%$, respectively (Table~\ref{tab:ablations}), supporting the contribution of learned configuration selection. Relative to their corresponding complete baselines, these variants reduce sequence length by $4.0\%$ and $2.9\%$, showing the benefit of the RTSP-Net router. Removing neural costs and scene embeddings increases sequence length by $3.0\%$ overall, ranging from $0.3\%$ in Empty World to $8.6\%$ in Cubby. The increase averages $4.8\%$ across Cubby, Dual Cubby, Mixed Random Obstacle, and Random Bars, where planned paths require the most additional travel beyond straight joint-space connections. These results support complementary contributions from learned selection, routing, and scene-conditioned costs. Euclidean costs remain effective for unobstructed paths, while improved predictions for blocked paths could further enhance sequence quality.

\begin{table}[t]
\centering
\caption{\scriptsize{Mean paired sequence-length increases (\%) relative to RTSP-Net, averaged equally over target counts and environments. $^\dagger$  OOD}}
\label{tab:ablations}
\scriptsize
\setlength{\tabcolsep}{1pt}
\renewcommand{\arraystretch}{1.15}
\begin{tabular*}{\columnwidth}
{@{\extracolsep{\fill}}l*{10}{c}@{}}
\hline
Variant
& Cubby
& \shortstack{Rand.\\Bars}
& \shortstack{Rand.\\Cyl.}
& \shortstack{Rand.\\Sph.}
& \shortstack{Table-\\top}
& \shortstack{Empty\\World}
& \shortstack{Dual\\Cubby$^\dagger$}
& \shortstack{Mixed\\Obs.$^\dagger$}
& \shortstack{Multi-\\Table$^\dagger$}
& All \\
\hline
w/o Neural Cost
& 8.6 & 2.4 & 1.6 & 1.4 & 2.6 & 0.3
& 4.8 & 3.2 & 2.0 & \textbf{3.0} \\
CTSP$^{\mathrm R}$
& 18.2 & 8.7 & 7.0 & 7.2 & 9.1 & 6.4
& 10.0 & 7.8 & 8.8 & \textbf{9.3} \\
CTSP-NC$^{\mathrm R}$
& 10.5 & 4.1 & 3.8 & 4.1 & 5.4 & 2.9
& 4.5 & 4.2 & 4.0 & \textbf{4.8} \\
\hline
\end{tabular*}%
\end{table}

\subsection{Hardware Case Study}

\begin{figure}[t]
\centering
\begin{tikzpicture}[scale=1]

\newcommand{\imgw}{0.45\columnwidth}
\newcommand{\imgh}{3.5cm}

\node[anchor=south west,inner sep=0] (imgA) at (0,3.6)
{\includegraphics[width=\imgw,height=\imgh]{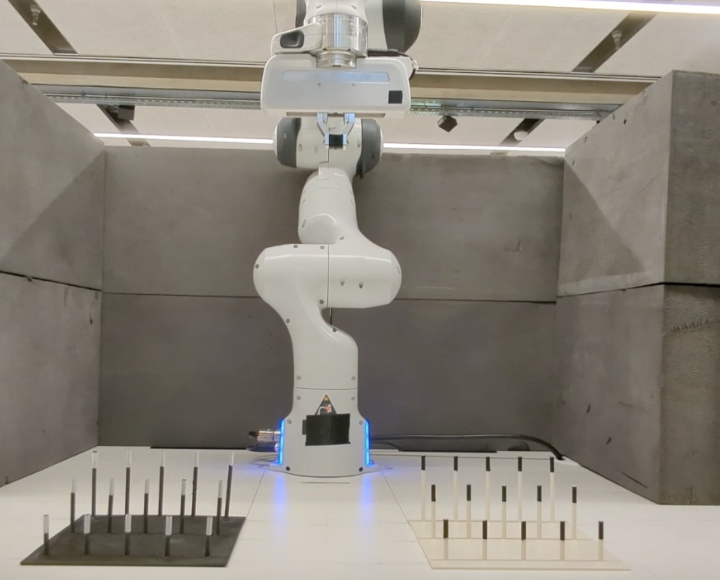}};
\node[anchor=south west,inner sep=0] (imgB) at (4.3,3.6)
{\includegraphics[width=\imgw,height=\imgh]{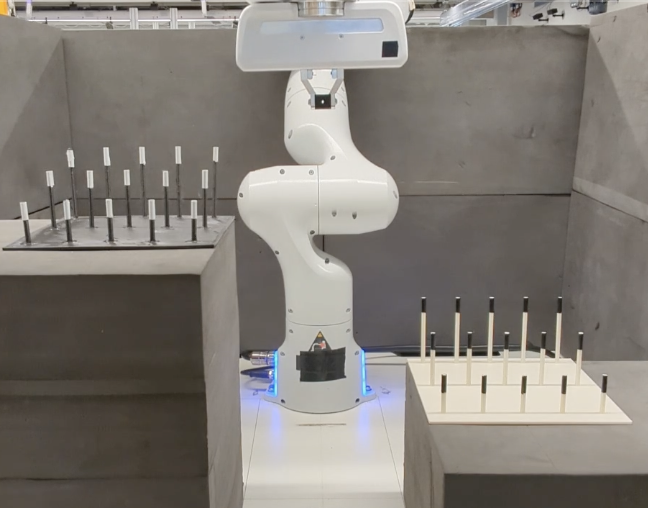}};
\node[anchor=north west] at (imgA.north west) {(a)};
\node[anchor=north west] at (imgB.north west) {(b)};

\end{tikzpicture}
\vspace{-0.3cm}
\caption{ \scriptsize Hardware case study where a Franka robot has to visit target points which are 6 cm above the protruding bars. (a) Setup 1: Panels at equal height. (b) Setup 2: Panels mounted on table with different heights.}
\label{fig:hw_fig}
\end{figure}

We evaluated RTSP-Net on a Franka Emika visiting $30$ target poses in each of two panel setups (Fig.~\ref{fig:hw_fig}). Orientations follow the top-down family used in simulation: roll, pitch, and yaw are sampled independently from $\mathcal{U}(2.5,3.5)$, $\mathcal{U}(-0.2,0.2)$, and $\mathcal{U}(-\pi,\pi)$, respectively, in radians. Thus, tilt and yaw vary across targets. Relative to CTSP, RTSP-Net reduces sequence length by $24.8\%$
($44.51$ to $33.48$~rad) in Setup~1 and $26.7\%$
($42.50$ to $31.15$~rad) in Setup~2. Trajectory execution times decrease
by $21.4\%$ ($117$ to $92$~s) and $21.6\%$ ($116$ to $91$~s),
respectively. In both cases, CTSP completes one panel before
moving to the next, while RTSP-Net uses a different order,
consistent with local clustering versus routing over the full
target set. See video at \href{https://sites.google.com/view/rtsp-net/}{https://sites.google.com/view/rtsp-net/}

\vspace{-0.1in}
\section{Conclusion}
\label{sec:conc}

We introduced RTSP-Net, a hierarchical reinforcement learning framework that couples target sequencing and IK configuration selection in cluttered workspaces. Its configuration selector and routing network use scene-conditioned neural cost estimates to guide sequence generation. Experiments demonstrate sequence-length reductions of up to $27\%$ in-distribution and $19\%$ out-of-distribution without retraining, while maintaining sub-second inference across the tested problem sizes achieving up to $43\times$ (using GPU acceleration) in configuration selection and sequence generation speedup. Future work will address remaining cost-estimation errors through broader training data and richer geometric representations. We will also investigate training a motion-cost foundation model across robotic embodiments, including multi-arm and mobile manipulators, to support task planning in service domains. {We will explore integrating RTSP-Net with language-based task planners to sequence independently executable target visits, with task-specific vision-language-action policies supporting execution.}

\vspace{-0.3cm}
\bibliographystyle{IEEEtran}
\bibliography{sample}

\end{document}

%% file: figs/fig_envs_2.tex
\begin{tikzpicture}[x=\columnwidth,y=\columnwidth,font=\scriptsize,
  tag/.style={anchor=north west,inner sep=1.2pt,fill=white,fill opacity=0.8,text opacity=1,rounded corners=1pt,font=\scriptsize\bfseries}]
  \node[anchor=north west,inner sep=0] (pa) at (0.0000,0.0000) {\includegraphics[width=0.245\columnwidth]{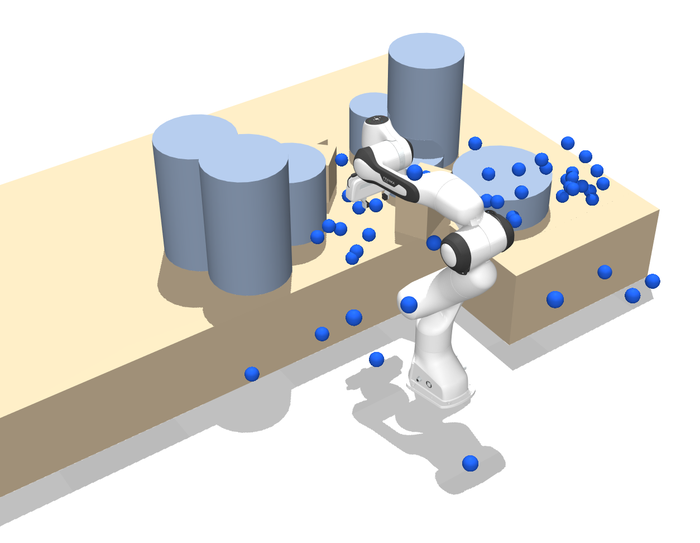}};
  \node[tag] at (pa.north west) {(a)};
  \node[anchor=north west,inner sep=0] (pb) at (0.2605,0.0000) {\includegraphics[width=0.245\columnwidth]{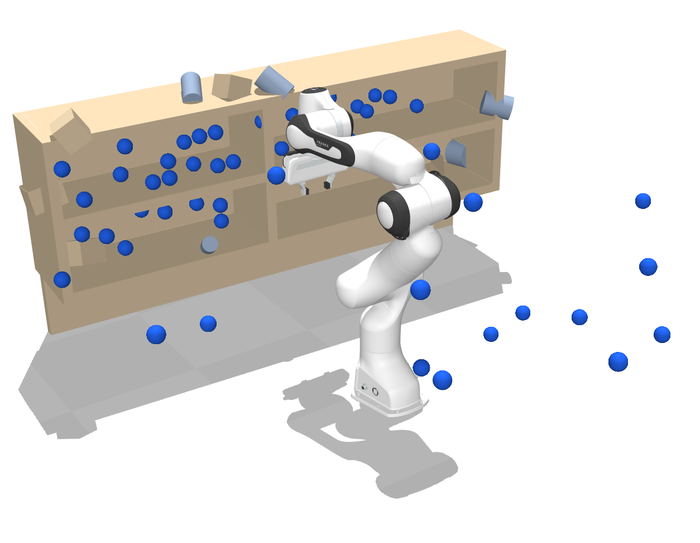}};
  \node[tag] at (pb.north west) {(b)};
  \node[anchor=north west,inner sep=0] (pc) at (0.0000,-0.2054) {\includegraphics[width=0.245\columnwidth]{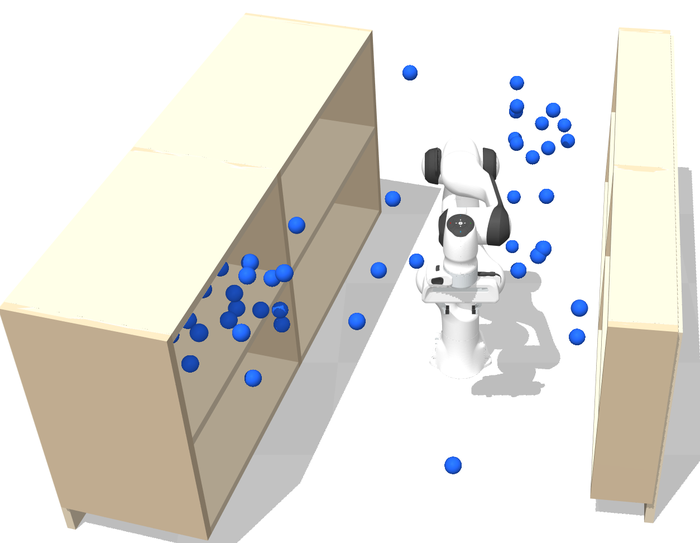}};
  \node[tag] at (pc.north west) {(c)};
  \node[anchor=north west,inner sep=0] (pd) at (0.2605,-0.2054) {\includegraphics[width=0.245\columnwidth]{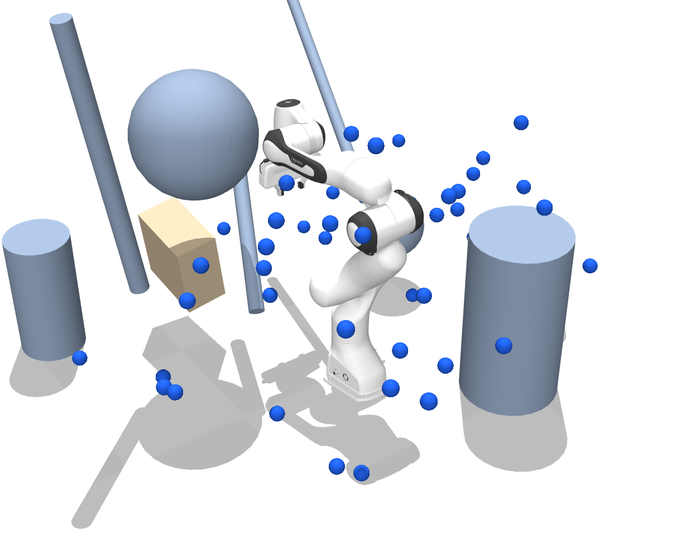}};
  \node[tag] at (pd.north west) {(d)};
  \node[anchor=north west,inner sep=0] at (0.5255,0) {\includegraphics[width=0.4745\columnwidth]{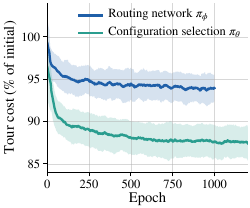}};
\end{tikzpicture}